\documentclass[letterpaper]{article}
\usepackage[preprint]{aaai2027}

\usepackage[hyphens]{url}  
\usepackage{graphicx} 
\usepackage{natbib}  
\usepackage{caption} 
\usepackage{amsmath}
\usepackage{amssymb}
\usepackage{amsthm}
\usepackage{thmtools}
\usepackage{mathpartir}
\usepackage{todonotes}
\usepackage[noend]{algpseudocode}
\usepackage[ruled]{algorithm}
\algrenewcommand\algorithmicindent{0.6em}
\usepackage{booktabs}
\usepackage{multirow}

\theoremstyle{definition}
\newtheorem{definition}{Definition}
\newtheorem{example}{Example}

\title{Verifiability by Typing for Tree Ensembles}
\author{Stefano Calzavara\textsuperscript{1}, Lorenzo Cazzaro\textsuperscript{2}, Maxime Cordy\textsuperscript{2}}
\affiliations{
\textsuperscript{1}Universit\`a Ca' Foscari Venezia, Italy\\
\textsuperscript{2}University of Luxembourg, Luxembourg
}

\newcommand{\R}{\mathbb{R}}
\newcommand{\N}{\mathbb{N}}
\newcommand{\feats}{\mathcal{X}}
\newcommand{\labels}{\mathcal{Y}}
\newcommand{\dataset}{\mathcal{D}}
\newcommand{\dtrain}{\dataset_{train}}
\newcommand{\dtest}{\dataset_{test}}

\newcommand{\node}[3]{N(#1, #2, #3)}
\newcommand{\leaf}[1]{L(#1)}
\newcommand{\type}[2]{#1 [#2]}

\newcommand{\spread}{\psi_p}

\begin{document}

\maketitle

\begin{abstract}
Robustness verification of tree ensembles is computationally hard, limiting the scalability of exact verification techniques. Recent research addresses this issue by restricting training to produce models that admit efficient verification, but relies on syntactic conditions that may be unnecessarily restrictive. We propose a semantic approach to efficient robustness verification based on a type system for tree ensembles. Types track both the thresholds tested by individual trees and the path conditions under which they are reached, enabling the certification of ensembles that violate previous syntactic restrictions, while still admitting efficient robustness verification. We prove a type safety theorem showing that attacks against well-typed ensembles can be decomposed into attacks against individual trees, and conversely composed from them. This enables the reuse of efficient verification algorithms originally designed for large-spread ensembles. We further present a type inference procedure and integrate it into a training algorithm that automatically learns well-typed ensembles. Experiments with an implementation on top of LightGBM show that our approach improves over prior techniques in terms of accuracy and robustness.
\end{abstract}

\section{Introduction}
Machine learning models can be fooled by evasion attacks, i.e., adversarial perturbations of inputs that lead the model to mispredict. To evaluate the performance of models deployed in adversarial settings, the research community introduced the \emph{robustness} measure, which generalizes the traditional accuracy metric to account for adversarial perturbations of test inputs~\cite{BiggioCMNSLGR13,SzegedyZSBEGF13,MadryMSTV18}. Intuitively, a classifier is robust on a given input if and only if it predicts its correct class despite all the possible adversarial perturbations. The robustness of a classifier is then defined as the percentage of test instances satisfying this property.

Unlike accuracy, robustness is computationally hard to assess due to its universal quantification over all the possible adversarial perturbations. For example, Kantchelian et al. first proved that the robustness verification problem is NP-hard for tree ensembles~\cite{KantchelianTJ16}. In later work, Wang et al. extended this negative result to stump ensembles for all $L_p$-norm attackers with $p \not\in \{0,\infty\}$~\cite{WangZCBH20}. Several papers proposed robustness verification approaches for tree ensembles, which have been carefully designed to mitigate the intractable nature of the problem they are dealing with~\cite{ChenZS0BH19,EinzigerGSS19,RanzatoZ20,TornblomN20,DevosMD21}. A distinct line of work advocates instead for a \emph{verifiable learning} approach, i.e., model training is restricted to enforce additional conditions on the tree ensemble aimed at simplifying robustness verification and making it tractable, possibly in polynomial time~\cite{CalzavaraCPP23,CalzavaraCLP25}. This enables the use of verification algorithms up to two orders of magnitude faster than state-of-the-art verification approaches.

Although useful, the ensemble conditions proposed in prior work are \emph{syntactic} in nature, as they simply forbid the use of specific thresholds during tree training. As a result, they are imprecise and may rule out thresholds that are harmless for the tractability of robustness verification, thereby imposing unnecessarily restrictive constraints on model training. In this paper, we instead take a \emph{semantic} approach to verifiable learning. Rather than banning thresholds outright, we propose a new approach that accounts for the semantics of prediction in tree ensembles and leads to strictly more permissive constraints than those enforced by simple syntactic recipes. Our approach is based on a \emph{type system}, a classic approach to the verification of semantic program properties that is routinely used by compilers and the programming language community. The type system assigns semantic abstractions to trees and propagates them through the ensemble, ensuring by construction that the resulting model satisfies conditions enabling efficient robustness verification.

\paragraph*{Contributions}
We here make the following contributions:
\begin{enumerate}
\item We propose a type-based approach to enforce efficient robustness verification for tree ensembles. Our type system is strictly more expressive than the syntactic conditions adopted by prior verifiable learning approaches~\cite{CalzavaraCPP23,CalzavaraCLP25}, while providing new insights into the structural properties of tree ensembles that make robustness verification intractable in the general case. The type system is equipped with a \emph{type inference} algorithm, which can automatically type-check trained tree ensembles and certify that they are amenable to efficient robustness verification.

\item We present a new training algorithm that integrates type inference into tree ensemble learning, thereby automatically producing models that are well-typed and hence amenable to efficient robustness verification. We implement the training algorithm as a patch to LightGBM~\cite{KeMFWCMYL17}, a popular library for boosted ensembles.

\item We evaluate our approach on public datasets and show that the additional expressiveness enabled by our type system yields practical benefits. In particular, our training algorithm produces ensembles that are more accurate and robust than counterparts trained with a state-of-the-art verifiable learning approach.
\end{enumerate}

\section{Background}

\subsection{Supervised Learning and Tree Ensembles}
Let $\feats = \R^d$ be a $d$-dimensional vector space of real-valued \emph{features} and let $\labels$ be a finite set of \emph{classes}. An \emph{instance} $\vec{x} \in \feats$ is a $d$-dimensional feature vector $\langle x_1,\ldots,x_d \rangle$. Each instance belongs to a single class, assigned by an unknown target function $f: \feats \rightarrow \labels$. The goal of \emph{supervised learning} is to build a \emph{classifier} $g: \feats \rightarrow \labels$ approximating $f$, starting from a \emph{training set} $\dtrain = \{\langle \vec{x}_i,f(\vec{x}_i) \rangle\}_i$. The performance of $g$ is normally assessed on a disjoint \emph{test set} $\dtest = \{\langle \vec{z}_i,f(\vec{z}_i) \rangle\}_i$.

Classifiers can have different shapes. In this work, we focus on \emph{tree ensembles}, which are a state-of-the-art models for predictions on tabular data. 

\begin{definition}[Tree Ensemble]
A \emph{regression tree} $t$ is inductively defined as follows: $(i)$ For any real-valued score $s \in \R$, the leaf $\leaf{s}$ is a regression tree; $(ii)$ For any feature $f \in \{1,\ldots,d\}$, threshold $v \in \R$ and regression trees $t_1,t_2$, the node $\node{in_f \leq v}{t_1}{t_2}$ is a regression tree. A \emph{tree ensemble} $\vec{t}$ is a finite, non-empty vector of regression trees.
\end{definition}

Given an instance $\vec{x} \in \feats$, the ensemble $\vec{t}$ predicts the class of $\vec{x}$ as follows. First, each regression tree $t_i$ in the ensemble returns the score $s_i$ stored in the leaf reached by routing $\vec{x}$ according to the outcome of the tests in its internal nodes. Then, the individual scores are summed together and transformed into a label $y \in \labels$ by means of a thresholding mechanism. For the binary classification case considered in this paper, we have $\labels = \{-1,+1\}$ and the positive label is returned when the sum of the scores reaches the threshold $\theta$. We write $\vec{t}(\vec{x}) = y$ to denote that $\vec{t}$ predicts the class $y$ for $\vec{x}$. A formal definition of these standard concepts (auxiliary to proofs) is reported in the technical appendix.

\subsection{Robustness Verification}
Robustness is a standard measure used to estimate the performance of classifiers deployed in an adversarial setting. It requires the classifier to perform a correct prediction on test instances despite all the possible adversarial perturbations that might take place on them, e.g., the attacker removes selected words from a spam message to make it look like ham. We model the attacker as a function $A: \feats \rightarrow 2^\feats$ mapping each instance into a set of possible perturbations (including the original instance). The adversarial perturbations are intended to preserve the true class of the original instance, e.g., spam, while fooling the classifier into performing a wrong prediction, e.g., ham.

\begin{definition}[Robustness]
The classifier $g$ is \emph{robust} against the attacker $A$ on the instance $\vec{x}$ if and only if $\forall \vec{z} \in A(\vec{x}): g(\vec{z}) = f(\vec{x})$, i.e., the classifier predicts the correct class for all the possible attack attempts.
\end{definition}

Based on the above definition of robustness, we can define the robustness measure $r_A(g,\dtest)$ by computing the percentage of test instances where the classifier $g$ is robust against $A$. In the following, we focus on standard attackers represented in terms of a mathematical norm, i.e., the attacker's capabilities are defined by a norm $p$ and a maximum perturbation $k$ (the \emph{budget}). Concretely, we let $A_{p,k}(\vec{x}) = \{\vec{z} \in \feats ~|~ ||\vec{z} - \vec{x}||_p \leq k\}$ for some $k \geq 0$ and some $p \in \N \cup \{0,\infty\}$. We assume $k \in \N \cup \{0\}$ when $p = 0$.

Robustness verification is NP-hard for tree ensembles~\cite{KantchelianTJ16,WangZCBH20}. Prior work showed that existing verification tools for tree ensembles do not scale to large models and proposed a new paradigm called \emph{verifiable learning}~\cite{CalzavaraCPP23,CalzavaraCLP25}. The key intuition of verifiable learning is that it is possible to identify restricted classes of tree ensembles admitting efficient robustness verification and then ensure that the learning algorithm only trains models belonging to such classes, thus avoiding scalability issues. A class of verifiable tree ensembles is called \emph{large-spread} ensembles.

\begin{definition}[Large-Spread Ensemble~\cite{CalzavaraCPP23,CalzavaraCLP25}]
\label{def:spread}
Given the ensemble $\vec{t} = \langle t_1, \dots, t_n \rangle$, its \emph{$p$-spread} $\spread(\vec{t})$ is the minimum value $||v-v'||_p$ computed for any $v,v'$ such that there exist two trees $t_i,t_j$ with $i \neq j$ such that $t_i$ contains a node of the form $\node{in_f \leq v}{t_l}{t_r}$ and $t_j$ contains a node of the form $\node{in_{f'} \leq v'}{t_l'}{t_r'}$ with $f = f'$. We say that $\vec{t}$ is \emph{large-spread} for $A_{p,k}$ iff $\spread(\vec{t}) > 2k$.
\end{definition}

The key advantage of large-spread ensembles is that the thresholds used in different trees are sufficiently far apart that each feature can be successfully attacked in at most one tree; hence the attacks against a large-spread ensemble can be composed from, and decomposed into, individual attacks against the trees of the ensemble. Since the robustness of regression trees can be verified in linear time~\cite{WangZCBH20}, the robustness of a large-spread ensemble can be efficiently verified by devising algorithms that combine the verification results of individual trees. For example, \cite{CalzavaraCPP23} proposes a polynomial time algorithm for random forest models, while~\cite{CalzavaraCLP25} presents a pseudo-polynomial time algorithm for boosted tree ensembles, thus covering the two most prominent classes of tree ensembles used in practice.
\section{Typing Verifiable Ensembles}
\label{sec:types}
We here propose a type system designed to certify that a tree ensemble admits an efficient robustness verification procedure. Our type system generalizes the syntactic large-spread condition proposed in prior work~\cite{CalzavaraCPP23,CalzavaraCLP25} with a more expressive analysis that takes the semantics of tree predictions into full account.

\subsection{Type System}
A \emph{type} $T$ is a set of \emph{pre-types} $\{\tau_1, \ldots, \tau_n\}$, where each $\tau_i$ has the form $\type{v}{\phi}$ for some threshold $v \in \R$ and some logical formula $\phi$. More precisely, the syntax of types is defined by the following productions:
\[
\begin{array}{rcccll}
    \textit{Formulas} & \quad & \phi & ::= & \multicolumn{2}{l}{\top ~|~ in_f \leq v ~|~ \neg \phi ~|~ \phi \wedge \phi} \\
    \textit{Pre-types} & \quad & \tau & ::= & \type{v}{\phi} & (v \in \R) \\
    \textit{Types} & \quad & T & ::= & \{\tau_1, \ldots, \tau_n\} & (n \geq 0) \\
\end{array}
\]

In the following, we write $in_f > v$ for $\neg (in_f \leq v)$. 

A \emph{typing environment} $\Gamma$ is a function mapping each feature $f \in \{1,\ldots,d\}$ to its corresponding type $T$. Typing rules for regression trees define judgments of the form $\Gamma; \phi \vdash t$, meaning that the regression tree $t$ is well-typed according to the typing environment $\Gamma$ and the formula $\phi$. Concretely, the typing environment $\Gamma$ defines the admissible thresholds for each tested feature and the formula $\phi$ tracks the tests successfully performed over the prediction paths of $t$, thus providing a sound account of the prediction semantics. The type system ensures that, if $t$ performs a test of the form $in_f \leq v$ on a prediction path satisfying $\phi$, then $\Gamma(f)$ contains a pre-type of the form $\type{v}{\phi'}$, where $\phi'$ is a formula implied by $\phi$ (denoted by $\phi \Vdash \phi'$). Typing rules {\sc (T-Node)} and {\sc (T-Leaf)} enforcing this are reported in the top part of Table~\ref{tab:typing-rules}.

\begin{table}[t]
\textbf{Typing rules for regression trees:}
\begin{mathpar}
\inferrule*[lab=(T-Node),width=1em]
{\exists \phi': \type{v}{\phi'} \in \Gamma(f) \wedge \phi \Vdash \phi' \\ \Gamma; \phi \wedge in_f \leq v \vdash t_1 \\ \Gamma; \phi \wedge in_f > v \vdash t_2}
{\Gamma; \phi \vdash \node{in_f \leq v}{t_1}{t_2}}

\inferrule*[lab=(T-Leaf)]
{}
{\Gamma; \phi \vdash \leaf{s}}
\end{mathpar}
\textbf{Typing rules for tree ensembles:}
\begin{mathpar}
\inferrule*[lab=(T-Tree)]
{\Gamma; \phi \vdash t}
{\Gamma; \phi \vdash_{p,k} \langle t \rangle}

\inferrule*[lab=(T-Ens),width=1em]
{\Gamma_1; \phi \vdash t_1 \\ \Gamma_2; \phi \vdash_{p,k} \langle t_2,\ldots,t_n \rangle \\ \Gamma_1 \sim_{p,k} \Gamma_2}
{\Gamma_1 \uplus \Gamma_2; \phi \vdash_{p,k} \langle t_1,\ldots,t_n \rangle}
\end{mathpar}
\caption{Typing rules for regression trees (top part) and tree ensembles (bottom part)}
\label{tab:typing-rules}
\end{table}

\begin{example}[Typing Trees]
Consider the regression tree $t = \node{in_1 \leq 4}{\node{in_2 \leq 1.8}{\leaf{+1}}{\leaf{-1}}}{\leaf{+1}}$, predicting the negative class if and only if the first feature is less than or equal to 4 and the second feature is greater than 1.8. Assuming $\Gamma(1) = \{\type{4}{\top}\}$ and $\Gamma(2) = \{\type{1.8}{in_1 \leq 4}\}$, we have $\Gamma; \top \vdash t$ thanks to the typing rules. Type-checking would also succeed if we let $\Gamma(2) = \{\type{1.8}{in_1 \leq 7}\}$ because $in_1 \leq 4 \Vdash in_1 \leq 7$, but it would fail if we rather let $\Gamma(2) = \{\type{1.6}{in_1 \leq 4}\}$ (because $1.6 \neq 1.8$) or $\Gamma(2) = \{\type{1.8}{in_1 \leq 2}\}$ (because $in_1 \leq 4 \not\Vdash in_1 \leq 2$).
\end{example}

The picture becomes more interesting when we move from regression trees to tree ensembles. Typing rules for tree ensembles define judgments of the form $\Gamma; \phi \vdash_{p,k} \vec{t}$, meaning that the ensemble $\vec{t}$ is well-typed according to the typing environment $\Gamma$, the formula $\phi$ and the attacker $A_{p,k}$. To understand how the typing rules for tree ensembles work, we first need a definition of \emph{compatible} typing environments.

\begin{definition}[Compatibility]
Given two typing environments $\Gamma_1,\Gamma_2$, we say that $\Gamma_1$ and $\Gamma_2$ are \emph{compatible} for the attacker $A_{p,k}$ (denoted $\Gamma_1 \sim_{p,k} \Gamma_2$) if and only if for all features $f$, whenever $\Gamma_1(f) = T_1$ and $\Gamma_2(f) = T_2$, we have that for all $\type{v_1}{\phi_1} \in T_1$ and all $\type{v_2}{\phi_2} \in T_2$ either $||v_1 - v_2||_p > 2k$ or $\phi_1 \wedge \phi_2 \Vdash \bot$. 
\end{definition}

The intuition of compatibility is readily explained. Let $t_1,t_2$ be two regression trees of the same tree ensemble. Assume that $\Gamma_1$ is a typing environment used to type-check $t_1$ and $\Gamma_2$ is a typing environment used to type-check $t_2$. If $\Gamma_1 \sim_{p,k} \Gamma_2$, we are sure that all features either respect the large-spread condition ($||v_1 - v_2||_p > 2k$) or are tested on incompatible prediction paths in the two trees ($\phi_1 \wedge \phi_2 \Vdash \bot$). In other words, any violation of the large-spread condition is actually spurious, because the two prediction paths where the violation takes place cannot ever be followed at the same time. If $\Gamma_1 \sim_{p,k} \Gamma_2$, the tree ensemble $\langle t_1,t_2 \rangle$ is well-typed under the typing environment $\Gamma = \Gamma_1 \uplus \Gamma_2$ such that $\Gamma(f) = \Gamma_1(f) \cup \Gamma_2(f)$ for all features $f$. Typing rules {\sc (T-Tree)} and {\sc (T-Ens)} capturing this intuition are reported in the bottom part of Table~\ref{tab:typing-rules}.

\begin{example}[Typing Ensembles]
\label{ex:ensemble}
Consider the trees $t_1 = \node{in_1 \leq 4}{\node{in_2 \leq 1}{\leaf{+1}}{\leaf{-1}}}{\leaf{+1}}$ and $t_2 = \node{in_1 \leq 9}{\leaf{+1}}{\node{in_2 \leq 1}{\leaf{+1}}{\leaf{-1}}}$. The ensemble $\langle t_1,t_2 \rangle$ violates the large-spread condition for any attacker, because feature 2 is tested in both trees with threshold 1. However, it is possible to observe the following:
\begin{itemize}
    \item If $\Gamma_1(1) = \{\type{4}{\top}\}$ and $\Gamma_1(2) = \{\type{1}{in_1 \leq 4}\}$, then $\Gamma_1; \top \vdash t_1$.
    \item If $\Gamma_2(1) = \{\type{9}{\top}\}$ and $\Gamma_2(2) = \{\type{1}{in_1 > 9}\}$, then $\Gamma_2; \top \vdash t_2$.
    \item If we consider the attacker $A_{1,2}$, we have $\Gamma_1 \sim_{1,2} \Gamma_2$. In fact, we have $||4-9||_1 = 5 > 2 \cdot 2$ for the feature 1 and $in_1 \leq 4 \wedge in_1 > 9 \Vdash \bot$ for the feature 2.
\end{itemize}

This implies that $\Gamma_1 \uplus \Gamma_2; \top \vdash_{p,k} \langle t_1,t_2 \rangle$, i.e., the type system accepts a tree ensemble that is rejected by the large-spread condition. This provides a preliminary insight about the additional expressiveness of typing compared to the large-spread condition.
\end{example}

\subsection{Type Safety}
At a high level, our goal is to prove that well-typed ensembles behave like large-spread ensembles along every possible prediction. Although a well-typed ensemble may syntactically contain nearby thresholds in different trees, typing ensures that such thresholds are never simultaneously traversed during prediction, which allows us to reap the benefits of the large-spread condition despite its apparent violation. 

Our \emph{type safety} theorem ensures that there exists an attack $\vec{z} \in A_{p,k}(\vec{x})$ against a well-typed tree ensemble $\langle t_1,\ldots,t_n \rangle$ if and only if it is possible to identify attacks $\vec{x} + \vec{\delta}_i$ against the individual regression trees such that $\bigoplus_{i = 1}^n ||\vec{\delta}_i||_p \leq k$, where:
\begin{equation*}\label{eq:operator_oplus}
\bigoplus_{i=1}^n ||\vec{\delta_i}||_p =
\begin{cases}
\sum_{i=1}^n || \vec{\delta}_i ||_0, & \textnormal{if } p = 0 \\
\underset{1 \leq i \leq n}{\max} \{|| \vec{\delta}_i ||_\infty\} & \textnormal{if } p = \infty \\
( \sum_{i=1}^n || \vec{\delta}_i ||_p^p )^{1/p} & \textnormal{if } p \in \mathbb{N}.
\end{cases}
\end{equation*}

In other words, the attacks against a well-typed ensemble can be composed from, and decomposed into, individual attacks against the trees of the ensemble, thus enabling the reuse of efficient robustness verification algorithms designed for large-spread ensembles that leverage similar insights~\cite{CalzavaraCPP23,CalzavaraCLP25}. The type safety theorem is proved using an auxiliary \emph{subject reduction} result, which ensures that typing is preserved along the prediction steps. This is a classic proof strategy for type systems, which we successfully adapt to our application setting. Formal statements and proofs are reported in the technical appendix.

\subsection{Type Inference}
The typing rules presented in Table~\ref{tab:typing-rules} allow one to type-check a tree ensemble with respect to a given typing environment $\Gamma$. We here show that this typing environment does not have to be provided manually as in our examples, but can be reconstructed from the structure of the tree ensemble, i.e., a successful type inference yields a typing environment that allows for type-checking. This is useful because we can automatically certify that a tree ensemble admits efficient robustness verification without manually providing $\Gamma$.

Type inference rules for regression trees define judgments of the form $\phi \vdash t: \Gamma$, meaning that $\Gamma$ is the typing environment inferred to type-check $t$ under the formula $\phi$. Intuitively, the type inference rules formalize a tree traversal that generates a typing environment $\Gamma$ containing correct information about $(i)$ the thresholds that are tested for each feature and $(ii)$ the logical conditions that are enforced by the tree structure. As such, type inference never fails: for all regression trees $t$, it is possible to identify a corresponding $\Gamma$ capturing the relevant information of $t$. Type inference rules for regression trees are given in the top part of Table~\ref{tab:type-inference}. The rules use the notation $[f_1 \mapsto T_1,\ldots,f_n \mapsto T_n]$ to represent the typing environment mapping each $f_i$ to $T_i$ as specified and all the other features to $\emptyset$. 

The picture is more interesting for tree ensembles, because it is clear that not all tree ensembles are well-typed by some typing environment. For example, consider the regression trees $t_1 = \node{in_1 \leq 4}{\leaf{+1}}{\leaf{-1}}$ and $t_2 = \node{in_1 \leq 5}{\leaf{+1}}{\leaf{-1}}$. If we consider the attacker $A_{1,2}$, it is not possible to identify a typing environment $\Gamma$ such that $\Gamma; \top \vdash_{1,2} \langle t_1,t_2 \rangle$. The reason is that type-checking $t_1$ requires a typing environment $\Gamma_1$ such that $\type{4}{\top} \in \Gamma_1(1)$, while type-checking $t_2$ requires a typing environment $\Gamma_2$ such that $\type{5}{\top} \in \Gamma_2(1)$, leading to $\Gamma_1 \not\sim_{1,2} \Gamma_2$. Since there exists no typing environment for $\langle t_1,t_2 \rangle$, a sound type inference algorithm cannot reconstruct any typing environment for this ensemble.

Type inference rules for tree ensembles define judgments of the form $\phi \vdash_{p,k} \vec{t}: \Gamma$, meaning that $\Gamma$ is the typing environment inferred to type-check $\vec{t}$ under the formula $\phi$ and the attacker $A_{p,k}$. Intuitively, the type inference rules reconstruct the typing environment by performing type inference over the individual regression trees of the ensemble and joining the corresponding typing environments using the $\uplus$ operator, as long as the inferred environments are pairwise compatible. Type inference rules formalizing this intuition are shown in the bottom part of Table~\ref{tab:type-inference}. The rules are sound, as established by the following theorem.

\begin{table}[t]
\textbf{Type inference rules for regression trees:}
\begin{mathpar}
\inferrule*[lab=(I-Node),width=1em]
{\Gamma_0 = [f \mapsto \{\type{v}{\phi}\}] \\ \phi \wedge in_f \leq v \vdash t_1: \Gamma_1 \\ \phi \wedge in_f > v \vdash t_2: \Gamma_2}
{\phi \vdash \node{in_f \leq v}{t_1}{t_2}: \Gamma_0 \uplus \Gamma_1 \uplus \Gamma_2}

\inferrule*[lab=(I-Leaf)]
{}
{\phi \vdash \leaf{s}: []}
\end{mathpar}
\textbf{Type inference rules for tree ensembles:}
\begin{mathpar}
\inferrule*[lab=(I-Tree)]
{\phi \vdash t: \Gamma}
{\phi \vdash_{p,k} \langle t \rangle: \Gamma}

\inferrule*[lab=(I-Ens),width=1em]
{\phi \vdash t_1: \Gamma_1 \\ \phi \vdash_{p,k} \langle t_2,\ldots,t_n \rangle: \Gamma_2 \\ \Gamma_1 \sim_{p,k} \Gamma_2}
{\phi \vdash_{p,k} \langle t_1,\ldots,t_n \rangle: \Gamma_1 \uplus \Gamma_2}
\end{mathpar}
\caption{Type inference rules for regression trees (top part) and tree ensembles (bottom part)}
\label{tab:type-inference}
\end{table}

\begin{restatable}[Soundness of Type Inference]{theorem}{inference}
\label{thm:inference}
The following statements hold true:
\begin{enumerate}
    \item If $\phi \vdash t: \Gamma$, then $\Gamma; \phi \vdash t$.
    \item If $\phi \vdash_{p,k} \vec{t}: \Gamma$, then $\Gamma; \phi \vdash_{p,k} \vec{t}$.
\end{enumerate}
\end{restatable}
\begin{proof}
The first point follows by induction on the structure of $t$. The second point follows by induction on the number of trees in the ensemble $\vec{t}$.
\end{proof}

A useful consequence of type inference is that all large-spread tree ensembles are well-typed. In fact, if a tree ensemble respects the large-spread condition, the typing environments inferred for the individual trees are pairwise compatible by construction, ensuring that the ensemble is well-typed. In turn, Example~\ref{ex:ensemble} shows that some ensembles violating the large-spread condition are well-typed, meaning that our type system is strictly more expressive than the syntactic requirements enforced by the large-spread condition.
\section{Training Verifiable Ensembles}
\label{sec:training}
In this section, we develop a new training algorithm that learns a well-typed tree ensemble from a training set of correctly labeled instances. The key idea of our proposal is to integrate the type inference algorithm within training.

\subsection{Training via Type Inference}
Our training algorithm leverages type inference to automatically learn a well-typed tree ensemble from a training set. For simplicity, we present tree training in terms of a recursive algorithm similar to a traditional textbook presentation of classic algorithms such as C4.5. This simplifies the soundness proof of the algorithm, as well as the presentation, because we are able to distill the key points of our training algorithm by highlighting in red the changes with respect to a well-known training process. The training algorithm is formalized in Algorithm~\ref{alg:training}, while its implementation for boosted trees in LightGBM is discussed in the next subsection. 

The function $\Call{Ens-Train}{\dtrain, n, p, k}$ takes as input the training set $\dtrain$, the desired number of trees $n$, and the norm $p$ and the budget $k$ modeling the attacker. The function returns a pair $\langle \vec{t}, \Gamma \rangle$ where $\vec{t}$ is an ensemble of $n$ trees trained on $\dtrain$ such that $\Gamma; \top \vdash_{p,k} \vec{t}$. The trees of the ensemble are trained by the auxiliary function $\Call{Tree-Train}{\dtrain, \Gamma, \phi, p, k}$, which implements a variant of a traditional tree learning algorithm, enforcing additional constraints to ensure that the final ensemble is well-typed. When $\Gamma = []$, no constraint is enforced and tree training operates as usual.

\begin{algorithm}[t]
\caption{Training well-typed tree ensembles}
\label{alg:training}
\begin{algorithmic}[1]
\small
\Function{Tree-Train}{$\dataset, \textcolor{red}{\Gamma, \phi, p, k}$}
\State{$\textit{best-split} \gets \bot$}
\State{$\textit{best-gain} \gets 0$}
\For{$f \in \{1,\ldots,d\}$} 
    \State{$V \gets \{v \in \R ~|~ \exists \langle \vec{x},y \rangle \in \dataset: x_f = v \wedge \textcolor{red}{\forall \type{v'}{\phi'} \in \Gamma(f): (||v - v'||_p > 2k \textnormal{ or } \phi \wedge \phi' \Vdash \bot)}\}$}
    \For{$v \in V$}
    \If{$G(\dataset, f, v) > \textit{best-gain}$}
        \State{$\textit{best-split} \gets (f,v)$}
        \State{$\textit{best-gain} \gets G(\dataset, f, v)$}
    \EndIf
    \EndFor
\EndFor
\If{$\textit{best-split} = (f^*,v^*)$}
    \State{$\dataset_l \gets \{\langle \vec{x},y \rangle \in \dataset ~|~ x_{f^*} \leq v^*\}$}
    \State{$t_l \gets \Call{Tree-Train}{\dataset_l, \textcolor{red}{\Gamma, \phi \wedge in_{f^*} \leq v^*, p, k}}$}
    \State{$\dataset_r \gets \{\langle \vec{x},y \rangle \in \dataset ~|~ x_{f^*} > v^*\}$}
    \State{$t_r \gets \Call{Tree-Train}{\dataset_r, \textcolor{red}{\Gamma, \phi \wedge in_{f^*} > v^*, p, k}}$}
    \State{\Return{$\node{in_{f^*} \leq v^*}{t_l}{t_r}$}}
\Else
    \State{$s^* \gets \Call{Assign-Score}{\dataset}$} 
    \State{\Return{$\leaf{s^*}$}}
\EndIf
\EndFunction
\Function{Ens-Train}{$\dtrain, n, p, k$}
\If{$n = 1$}
    \State{$t_1 \gets \Call{Tree-Train}{\dtrain, [], \top, p, k}$} 
    \State{$\Gamma \gets \Call{Type-Inference}{t_1}$} 
    \State{$\Return{\langle \langle t_1 \rangle, \Gamma \rangle}$}
\Else
    \State{$\langle \langle t_1,\ldots, t_{n-1} \rangle, \Gamma_1 \rangle \gets \Call{Ens-Train}{\dtrain, n - 1, p, k}$}
    \State{$t_n \gets \Call{Tree-Train}{\dtrain, \Gamma_1, \top, p, k}$} 
    \State{$\Gamma_2 \gets \Call{Type-Inference}{t_n}$} 
    \State{\Return{$\langle \langle t_1,\ldots, t_n \rangle, \Gamma_1 \uplus \Gamma_2 \rangle$}}
\EndIf
\EndFunction
\end{algorithmic} 
\end{algorithm}

Ensemble training is defined by a recursive algorithm operating as follows. If $n = 1$, a single regression tree $t_1$ is trained using a traditional learning algorithm and the invocation of the type inference algorithm on $t_1$ identifies a typing environment $\Gamma$ such that $\Gamma; \top \vdash t_1$, which leads to $\Gamma; \top \vdash_{p,k} \langle t_1 \rangle$. The algorithm then returns $\langle \langle t_1 \rangle, \Gamma \rangle$. If instead $n > 1$, the algorithm first recursively trains a sub-ensemble $\langle t_1,\ldots, t_{n-1} \rangle$ and identifies a typing environment $\Gamma_1$ such that $\Gamma_1; \top \vdash_{p,k} \langle t_1,\ldots, t_{n-1} \rangle$. The last tree $t_n$ is trained with additional restrictions enforcing that the invocation of the type inference algorithm on $t_n$ returns a typing environment $\Gamma_2$ such that $\Gamma_2; \top \vdash t_n$ and $\Gamma_1 \sim_{p,k} \Gamma_2$. This ensures that $\Gamma_1 \uplus \Gamma_2; \top \vdash_{p,k} \langle t_1,\ldots,t_n \rangle$, hence the algorithm returns $\langle \langle t_1,\ldots,t_n \rangle, \Gamma_1 \uplus \Gamma_2 \rangle$.

To understand how our revised tree training algorithm enforces the constraint $\Gamma_1 \sim_{p,k} \Gamma_2$, we recap how standard tree training works. Tree training is a recursive, greedy process. At first, the tree consists of a single leaf predicting a score computed based on the class distribution of the entire training set $\dtrain$. The training algorithm operates by replacing leaves with new nodes. If $\dataset \subseteq \dtrain$ is the subset of the training set reaching a given leaf, the algorithm iterates over all the possible features $f$ and thresholds $v$ available in $\dataset$ to find the best way to separate the data based on a measure called \emph {split gain}, denoted $G(\dataset, f, v)$. Intuitively, $G(\dataset, f, v)$ estimates how much the tree performance may improve if the algorithm grew the tree by introducing the new test $in_{f} \leq v$, thus replacing the leaf with a new internal node. Once the best split $(f^*,v^*)$ is found, the algorithm builds a new node with the test $in_{f^*} \leq v^*$ and recursively grows subtrees on the training data assigned to the left and the right of the node. 

Our revised variant of tree training restricts the set of candidate splits to ensure that the typing environment $\Gamma_2$ inferred for the last trained tree $t_n$ is compatible with the typing environment $\Gamma_1$ that type-checks the sub-ensemble $\langle t_1,\ldots,t_{n-1} \rangle$. In particular, the algorithm learns the best split over a restricted set of thresholds $V$ (line 5) defined to ensure the compatibility of the two typing environments $\Gamma_1$ and $\Gamma_2$ by construction.

The following theorem formalizes the correctness of the ensemble training algorithm, i.e., any tree ensemble learned using the algorithm is well-typed, hence admits efficient robustness verification. The proof is in the technical appendix.

\begin{restatable}[Soundness of Training]{theorem}{training}
\label{thm:training}
If $\langle \vec{t}, \Gamma \rangle \gets \Call{Ens-Train}{\dtrain,n,p,k}$, then $\Gamma; \top \vdash_{p,k} \vec{t}$.
\end{restatable}

\subsection{Implementation}
\label{sec:implementation}

We implement Algorithm~\ref{alg:training} as a patch to LightGBM~\cite{KeMFWCMYL17}, a widely adopted library for boosted tree ensembles, primarily by modifying the component implementing $\Call{Tree-Train}{}$. Concretely, the patch $(i)$ maintains the typing environment $\Gamma$ across boosting rounds, $(ii)$ restricts the set of candidate thresholds $V$ evaluated by the split finder (line 5), and $(iii)$ merges into $\Gamma$ the typing environment inferred from the tree grown at the end of each round, that just requires a single traversal of the new tree. 

The only non-standard operation of tree training is the check $\phi \wedge \phi' \Vdash \bot$ at line 5. The formulas built by Algorithm~\ref{alg:training} and by type inference are just conjunctions of atoms of the form $in_f \leq v$ and $in_f > v$. Any such conjunction $\phi''$ can be described by a pair of vectors $\mathit{bounds}(\phi'') = (\vec{L},\vec{U})$, where $L_f = \max\, \{v \mid (in_f > v) \in \phi''\}$ and $U_f = \min\, \{v \mid (in_f \leq v) \in \phi''\}$ define the lower bound and the upper bound of each feature $f$ (here, we assume $\max\, \emptyset = -\infty$ and $\min\, \emptyset = +\infty$). Checking whether $\phi'' \vdash \bot$ is thus equivalent to checking whether there exists a feature $f$ such that $L_f \geq U_f$. This can be done in $O(d)$ time, where $d$ is the number of features. The training algorithm then does not explicitly represent conjunctive formulas $\phi''$, but just updates and operates with $\mathit{bounds}(\phi'')$ during tree construction. This representation is maintained in constant time upon node expansion, since each child node inherits the predicate of its parent and just tightens one bound (lines 12 and 14).
 Hence, the candidate thresholds to test at line 5 can be efficiently obtained by paying an additional $O(d)$ cost for each threshold that violates the original large-spread condition.
\section{Experimental Evaluation}
\label{sec:experiments}

We finally report on the practical benefits enabled by our type-based approach to verifiability. In particular, our training algorithm allows one to learn well-typed models that are superior to large-spread ensembles. Moreover, training remains efficient and amenable for practical adoption.

\subsection{Experimental Setup}
We perform our experiments on public datasets, reported in Table~\ref{tab:datasets}, and spanning a wide range of sizes and class balances. We select only tabular datasets because they are particularly suited for tree ensembles. Additional details of the experimental setup are reported in the technical appendix. 

\subsubsection{Baselines} 
We compare large-spread boosted ensembles trained using the algorithm in~\cite{CalzavaraCLP25} with well-typed boosted ensembles trained using the algorithm proposed in this paper.

\subsubsection{Metrics} 
We evaluate the trained models in terms of predictive performance and robustness. Predictive performance is estimated using either accuracy (for balanced datasets) or macro-averaged F1 (for imbalanced datasets). Robustness is measured as an evasion-aware variant of the chosen performance measure, where each test instance that is not robustly classified under evasion attacks is marked as mispredicted. We perform robustness verification using the efficient verification algorithm for large-spread ensembles in~\cite{CalzavaraCLP25}, which generalizes to well-typed ensembles by our type safety theorem. 

\subsubsection{Model Training} 
Each dataset is randomly partitioned into a training set, a test set and a validation set. The models are trained using hyperparameter tuning over different maximum numbers of trees $\{50, 100, 200, 500\}$ and maximum numbers of leaves $\{16,32,64,128,256\}$. We select the models that achieve the highest mean of predictive performance and robustness on the validation set, which is feasible because robustness verification is provably efficient by construction.

\subsubsection{Statistical Tests} 
The presented results are averages over ten runs with different random splits of the datasets. Statistical significance of any reported improvements of well-typed ensembles is assessed by using the one-sided Wilcoxon signed-rank test, for the null hypothesis that well-typed ensembles do not improve over large-spread ones, with $p$-value lower than or equal to 0.05.

\begin{table}[t]
  \centering
  \caption{Datasets used in the experimental evaluation.}
  \label{tab:datasets}
  \begin{tabular}{lrrl}
    \toprule
    Dataset & \# Instances & \# Features & Distribution \\
    \midrule
    Covtype        & 581,012 & 54 & 51\%/49\% \\
    Ijcnn1         & 141,691 & 22 & 90\%/10\% \\
    URL            & 11,430 & 63 & 50\%/50\% \\
    Wine           & 6,497 & 14 & 80\%/20\% \\
    Calhouse       & 20,640 & 8 & 50\%/50\% \\
    Ldpa           & 164,860 & 16 & 53\%/47\% \\
    Poker          & 300,000 & 10 & 50\%/50\% \\
    \bottomrule
  \end{tabular}
\end{table}

\subsection{Experimental Results}
Table~\ref{tab:results} reports the predictive performance and robustness of the different models, against the $L_\infty$-attacker with budget $k = 0.001$. The table shows that the use of typing increases both predictive performance and robustness with respect to large-spread ensembles.

\begin{table}[t]
  \centering
  \caption{Average predictive performance and robustness on the test set over ten runs for large-spread and well-typed ensembles. The best results are in bold and $^{\dagger}$ marks the improvements which are statistically significant.}
  \label{tab:results}
  \begin{tabular}{lcccc}
    \toprule
    & \multicolumn{2}{c}{Large-spread} & \multicolumn{2}{c}{Well-typed} \\
    \cmidrule(lr){2-3}\cmidrule(lr){4-5}
    Dataset & Perf. & Rob. & Perf. & Rob. \\
    \midrule
    Covtype  & $0.81$ & $0.69$ & $\mathbf{0.84}^{\dagger}$ & $\mathbf{0.73}^{\dagger}$ \\
    Ijcnn1   & $0.93$ & $0.89$ & $\mathbf{0.94}^{\dagger}$ & $\mathbf{0.90}^{\dagger}$ \\
    URL      & $0.89$ & $0.68$ & $\mathbf{0.90}^{\dagger}$ & $\mathbf{0.70}^{\dagger}$ \\
    Wine     & $0.75$ & $0.73$ & $\mathbf{0.77}^{\dagger}$ & $\mathbf{0.75}^{\dagger}$ \\
    Calhouse & $\mathbf{0.86}$ & $0.81$ & $\mathbf{0.86}$ & $\mathbf{0.82}^{\dagger}$ \\
    Ldpa     & $0.82$ & $0.81$ & $\mathbf{0.83}^{\dagger}$ & $\mathbf{0.82}^{\dagger}$ \\
    Poker    & $0.76$ & $0.75$ & $\mathbf{0.82}^{\dagger}$ & $\mathbf{0.81}^{\dagger}$ \\
    \bottomrule
  \end{tabular}
\end{table}

\subsubsection{Predictive Performance} 
We first observe that in all cases, the performance of well-typed ensembles is superior or equal to that of the large-spread ensembles. Well-typed ensembles improve over their large-spread counterparts on six datasets out of seven, recovering at least one point of performance. The largest improvements are observed on Covtype and Poker, where accuracy grows from $0.81$ to $0.84$ and from $0.76$ to $0.82$, respectively, and the improvements are statistically significant on six datasets. This is a positive result: the class of well-typed ensembles subsumes the class of large-spread ensembles, hence typing can only enlarge the set of models available to the training algorithm, yet nothing guarantees that a greedy learner takes advantage of such additional models. Our experiments show that the thresholds readmitted by typing are indeed useful in practice.

\begin{table}[t]
  \centering
  \caption{Average size of the models in the hyperparameter grid and average total grid-search training time (seconds) of the search, for large-spread and well-typed ensembles against the $L_\infty$-attacker with budget $k = 0.001$. Trees and Nodes denote the average numbers of trees and nodes per model. All the values are averaged over the ten dataset splits.}
   \label{tab:training-time}
  \setlength{\tabcolsep}{3pt}
  \begin{tabular}{lcccccc}
    \toprule
    & \multicolumn{3}{c}{Large-spread} & \multicolumn{3}{c}{Well-typed} \\
    \cmidrule(lr){2-4}\cmidrule(lr){5-7}
    Dataset & Trees & Nodes & Time & Trees & Nodes & Time \\
    \midrule
    Covtype  & $49$  & $4{,}390$ & $51.9$ & $77$  & $8{,}091$ & $149.7$ \\
    Ijcnn1   & $35$  & $3{,}159$ & $20.3$ & $49$  & $4{,}980$ & $83.2$ \\
    URL      & $42$  & $2{,}803$ & $9.0$  & $52$  & $4{,}134$ & $32.9$ \\
    Wine     & $212$ & $3{,}689$ & $11.6$ & $212$ & $5{,}207$ & $27.8$ \\
    Calhouse & $21$  & $1{,}772$ & $5.9$  & $32$  & $3{,}154$ & $27.1$ \\
    Ldpa     & $180$ & $8{,}433$ & $106.0$ & $193$ & $10{,}677$ & $202.1$ \\
    Poker    & $116$ & $17{,}861$ & $480.4$ & $159$ & $24{,}503$ & $1{,}320.8$ \\
    \bottomrule
  \end{tabular}
\end{table}

\subsubsection{Robustness} 
The robustness results follow the same trend as those observed for predictive performance; the thresholds admitted by our type system improve robustness rather than trading it off. In particular, well-typed ensembles recover at least one point of robustness on all seven datasets, and the improvement is statistically significant in all the cases. The largest gains are again observed on Covtype and Poker, where robustness increases from $0.69$ to $0.73$ and from $0.75$ to $0.81$, respectively. On Calhouse, typing does not improve predictive performance, but the models learned by our algorithm are one point more robust, meaning that the thresholds readmitted by typing are harder to attack.

\subsection{Training Efficiency}
Table~\ref{tab:training-time} reports the total time spent to train the ensembles of the hyperparameter grid for both model classes. As it turns out, the use of typing increases the training time by a factor ranging between 2x and 5x depending on the dataset. The overhead is acceptable for practical adoption, because grid search can be performed in a matter of minutes in all cases; we observed the slowest training time for the Poker dataset, where model training required a total amount of around 22 minutes. For the other datasets, training takes from around 30 seconds to less than five minutes.

Remarkably, we observe that the overhead is not just a consequence of the increased complexity of the training algorithm, but also comes from the increased model sizes enabled by readmitting thresholds which the large-spread condition rejects. In other words, the hypothesis space considered during training is larger for well-typed ensembles than for large-spread ensembles. As a matter of fact, the table shows that well-typed ensembles include many more trees and nodes than large-spread ensembles. For example, well-typed ensembles trained over the Poker dataset have around 40 more trees and around 37\% more nodes on average than large-spread ensembles. Such larger models improve both predictive power and robustness (Table~\ref{tab:results}), and their size is part of the reason why they are more expensive to train.

\subsection{Additional Experiments}
In the technical appendix, we also compare the total robustness verification time for large-spread ensembles and well-typed ensembles, showing that the expressiveness gained by typing comes at low verification cost. Moreover, we also present robustness results for an $L_1$-attacker.
\section{Related Work}
Prior work proved that the robustness verification problem is NP-hard for tree ensembles~\cite{KantchelianTJ16,WangZCBH20}. Exact verification approaches based on MILP~\cite{KantchelianTJ16} or abstract interpretation~\cite{CalzavaraFL20}, such as Silva~\cite{RanzatoZ20}, and anytime search~\cite{DevosMD21}, often face scalability issues for large tree ensembles, as also experimentally confirmed in prior work~\cite{CalzavaraCPP23,CalzavaraCLP25}. Verifiable learning has been proposed to avoid the intractability of robustness verification by design, with applications to random forest models~\cite{CalzavaraCPP23} and boosted ensembles~\cite{CalzavaraCLP25}. As explained, however, previous proposals relied on a simple syntactic condition for verifiability called the large-spread condition, which is strictly less expressive than the type-based approach proposed in this paper.

Several papers also proposed algorithms to train tree ensembles that are robust against evasion attacks~\cite{KantchelianTJ16,ChenZBH19,Andriushchenko019,CalzavaraLTAO20,VosV21,GuoTGZ22}. Our work is complementary, because our training algorithm does not optimize the ensemble for robustness, but rather guarantees that the trained ensemble belongs to a class admitting efficient robustness verification. Robustness is therefore not directly optimized by our method, although it may improve indirectly as a consequence of the structural restrictions imposed during training. Indeed, prior work already showed that restrictions like the large-spread condition may empirically improve the robustness of the trained ensemble~\cite{CalzavaraCPP23,CalzavaraCLP25}. Moreover, efficient robustness verification may enable the use of robustness as a model-selection criterion during hyperparameter search, favoring models that are more robust. 

Finally, we observe that previous research on other machine learning models also studied how to improve the efficiency of robustness verification from different perspectives, using pruning~\cite{GuidottiLPT20}, binarization~\cite{JiaR20} or training/verification co-design~\cite{XiaoTSM19, Liu0S000025}. While these approaches improve verification scalability in practice, they do not establish a formal complexity reduction for robustness verification. Moreover, this research applies to neural networks, while our work focuses on tree ensembles, well-suited models for tabular data.
\section{Conclusion}
We presented a type-based approach to verifiable learning for tree ensembles. By tracking both thresholds and path conditions, our type system certifies a broader class of models than prior syntactic restrictions, while preserving efficient robustness verification. We proved a type safety theorem, developed a type inference procedure, and integrated it into a LightGBM-based training algorithm for learning well-typed boosted ensembles. Our experiments show that the additional expressiveness of typing yields practical benefits in terms of accuracy and robustness, while keeping training efficient. As future work, we would like to explore the generality of our type-based analysis to deep neural networks.
\paragraph{Use of Generative AI} We disclose the usage of Claude Opus 5.0 for grammar checking and language polishing.

\bibliography{biblio}

\end{document}